\documentclass[10pt]{article}
\usepackage{iftex}
\ifPDFTeX
  \pdfoutput=1
  \usepackage[T1]{fontenc}
  \usepackage[utf8]{inputenc}
\fi
\usepackage{arxiv}
\usepackage{newtxtext,newtxmath,microtype,graphicx,booktabs,tabularx,array,listings,enumitem}
\usepackage[numbers,sort&compress]{natbib}
\usepackage{caption}
\usepackage[dvipsnames]{xcolor}
\usepackage{tcolorbox}
\tcbuselibrary{skins,listings}
\usepackage{tikz}
\usetikzlibrary{positioning,arrows.meta,fit,calc,backgrounds}
\usepackage[hyphens]{url}

\definecolor{schematitlebg}{RGB}{48,54,62}
\definecolor{schemabg}{RGB}{249,250,251}
\definecolor{schemaborder}{RGB}{110,118,129}
\definecolor{keywordblue}{RGB}{25,70,160}

\definecolor{bpOurs}{RGB}{0,114,178}
\definecolor{bpPrior}{RGB}{213,94,0}
\definecolor{bpData}{RGB}{0,158,115}
\definecolor{bpAccent}{RGB}{230,159,0}
\definecolor{bpGray}{RGB}{110,110,110}
\definecolor{bpLight}{RGB}{238,238,238}
\colorlet{bpOursFill}{bpOurs!16}
\colorlet{bpPriorFill}{bpPrior!14}
\colorlet{bpDataFill}{bpData!14}
\colorlet{bpAccentFill}{bpAccent!15}

\tikzset{
  bp/base/.style   ={draw=black!70, line width=0.55pt, rounded corners=2.5pt, align=center,
                     font=\sffamily\fontsize{6.5}{8.2}\selectfont, inner sep=5pt},
  bp/module/.style ={bp/base, fill=white},
  bp/frozen/.style ={bp/base, fill=bpLight, draw=bpGray, text=black!85},
  bp/ours/.style   ={bp/base, fill=bpOursFill, draw=bpOurs, line width=0.75pt},
  bp/prior/.style  ={bp/base, fill=bpPriorFill, draw=bpPrior, line width=0.7pt},
  bp/data/.style   ={bp/base, fill=bpDataFill, draw=bpData, line width=0.7pt},
  bp/accent/.style ={bp/base, fill=bpAccentFill, draw=bpAccent, line width=0.7pt},
  bp/flow/.style   ={-{Latex[length=1.6mm]}, line width=0.65pt, black!75},
  bp/edge/.style   ={font=\sffamily\fontsize{6.5}{7.5}\selectfont, text=black!85},
  bp/lane/.style   ={draw=bpGray!75, dashed, line width=0.6pt, rounded corners=4pt, inner sep=6pt},
  bp/note/.style   ={font=\sffamily\fontsize{6.5}{7.5}\selectfont, text=bpGray, align=center},
}

\usepackage[colorlinks=true,linkcolor=MidnightBlue,citecolor=MidnightBlue,urlcolor=MidnightBlue]{hyperref}
\hypersetup{
  pdfkeywords={Embodied Intelligence, Coding Agents, Multi-Engine Simulation, Scene Synthesis, Task Validation, Robot Policy Evaluation},
  pdftitle={Unisis: AI Agent for Embodied Intelligence that Enables Simulation, Rendering, Synthesis, Learning, Validation, and Deployment},
  pdfauthor={Yongzheng Lai, Tao Wang, Kaiyuan Liu, Hengyu Zhang, Daoguo Dong}
}

\shorttitle{Unisis: AI Agent for Embodied Intelligence}
\setlist{itemsep=2pt plus 1pt,topsep=4pt plus 1pt,parsep=0pt,partopsep=0pt,leftmargin=*}

\makeatletter
\ExplSyntaxOn
\NewDocumentCommand{\code}{m}{%
  \begingroup
  \fontsize{\dimexpr\f@size\p@ * 92 / 100\relax}{\f@baselineskip}\ttfamily
  \tl_set:Nx \l_tmpa_tl { \tl_to_str:n {#1} }
  \regex_replace_all:nnN { ([/.:=]) } { \1 \c{allowbreak} } \l_tmpa_tl
  \regex_replace_all:nnN { _ } { \c{textunderscore} \c{allowbreak} } \l_tmpa_tl
  \regex_replace_all:nnN { - } { - \c{kern} 0pt } \l_tmpa_tl
  \tl_use:N \l_tmpa_tl
  \endgroup
}
\ExplSyntaxOff
\makeatother

\title{Unisis: AI Agent for Embodied Intelligence\\that Enables Simulation, Rendering, Synthesis,\\Learning, Validation, and Deployment}
\author{
  Yongzheng Lai$^{1,*}$ \quad Tao Wang$^{1,*}$ \quad Kaiyuan Liu$^{2,*}$ \quad Hengyu Zhang$^{1,*}$ \quad Daoguo Dong$^{2,\dagger}$\\[3pt]
  $^{1}$East China Normal University \quad $^{2}$Fudan University\\[3pt]
  \texttt{\url{https://github.com/unisis-lab/unisis}}
}
\date{}

\begin{document}
\maketitle
{\renewcommand{\thefootnote}{}\begin{NoHyper}\footnotetext{\hspace*{-1.8em}$^{*}$Equal contribution.\quad $^{\dagger}$Corresponding author.}\end{NoHyper}}

\begin{abstract}
We present Unisis, an open-source platform for coding agents and robotics researchers working across simulation, rendering, scene synthesis, learning, validation, and deployment. A robotics pipeline can run to completion while recording actions that the environment never received or evaluating a scene whose movable objects were frozen during repair. Unisis makes these errors observable through a shared Python API, a JSON command line, and five domain skills. It checks scene repairs against physical constraints, separates visualization from physics observations, and records commands after action clipping in isolated policy workflows. In a Franka reaching test, the maximum pairwise distance between final end-effector positions was 0.17~mm across Genesis, MuJoCo, and Newton. In a separate trajectory test on Newton, \code{SolverSteel} outperforms \code{SolverXPBD} by reducing arm tracking RMSE by 24.4\%. An audit of native LIBERO trajectories found that every recorded environment input matched the command obtained by independently clipping the policy output. Across three additional tasks with fixed initial states, $\pi_{0.5}$ succeeded in 9/9 native episodes and 8/9 on each of Newton and Genesis.
\end{abstract}

\keywords{Embodied Intelligence \and Coding Agents \and Multi-Engine Simulation\\Scene Synthesis \and Task Validation \and Robot Policy Evaluation}

\section{Introduction}
\label{sec:intro}
Consider a coding agent asked to build a tabletop scene, check that the objects settle, and evaluate a robot policy. Each step uses familiar tools, including physics engines such as MuJoCo, Genesis, and Newton~\citep{todorov2012mujoco,genesis,newton}, robotics environments~\citep{robosuite,maniskill3,isaaclab,mujoco_playground,roboverse}, and manipulation benchmarks~\citep{libero,simpler}. The agent must also determine whether a scene repair preserved the task and which action the environment received.

A successful process exit gives little evidence about either question. A generated scene may pass schema checks while a movable object tips over during simulation. A repair that fixes the object in place can make the stability test pass while making the manipulation task impossible. During collection, a task adapter may clip a proposed command before passing it to the environment. Logging the proposal then pairs an observation with the wrong action. A simulator that reuses an observation buffer can also overwrite the pre-action state before it reaches the recorder.

\begin{figure}[t]
\centering
\includegraphics[page=1,width=\linewidth,trim=12bp 12bp 12bp 12bp,clip]{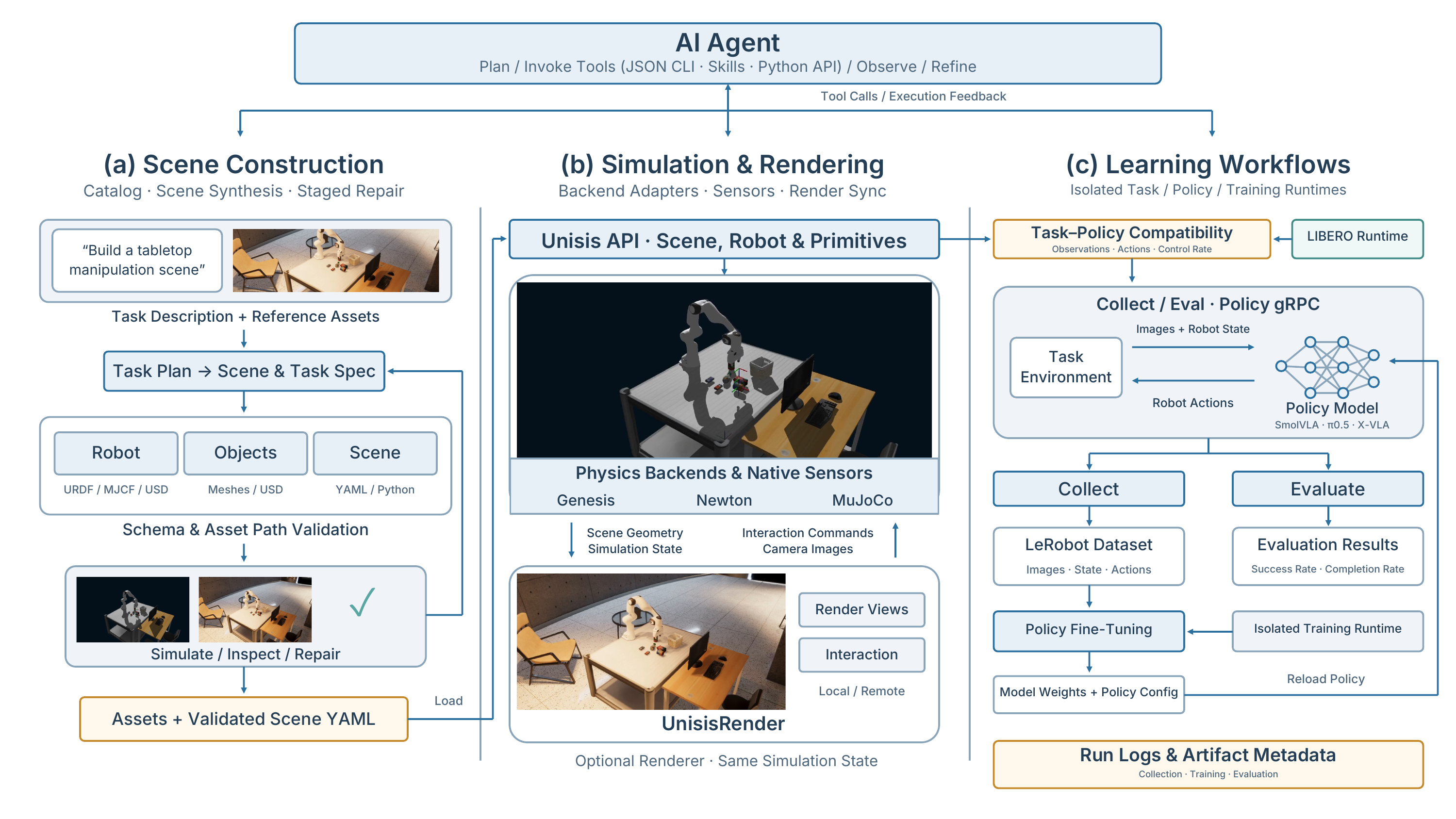}
\caption{\textbf{Unisis connects scene construction, simulation, and learning.} The scene workflow passes validated YAML to the simulation API. Policy workers exchange observations and actions with the task environment over gRPC. UnisisRender receives scene updates independently of the policy observation stream.}
\label{fig:architecture}
\end{figure}

Unisis (Figure~\ref{fig:architecture}) gives the agent explicit checks at each step. The same Python API exposes scene construction, stepping, and sensing across three physics engines. A separate renderer receives poses and meshes without adding presentation geometry to the physics scene. The scene workflow checks repairs against the preceding configuration and records the files used for verification. During data collection, the worker copies observations before stepping and records the action reported by the task adapter. Isolated workers let the benchmark and the policy use different package versions.

Unisis builds on existing simulation and learning tools. Where RoboVerse~\citep{roboverse} provides abstractions for moving tasks and assets across simulators, we focus on the evidence that a coding agent can inspect after a change. Scene generation systems such as RoboGen, SceneSmith, and SAGE~\citep{robogen,scenesmith,sage} motivate checks that preserve object mobility and gravity across repairs. For LIBERO and LeRobot~\citep{libero,lerobot}, we expose observation and action contracts at the boundary between the task and policy processes.

To distinguish agreement between engines from accuracy relative to a target, we measure both distances in one reach. In this test, the three engines finish within 0.17~mm of each other and about 4.5~mm from the target. For the solver comparison on Newton, we measure joint tracking over a complete trajectory. We then check recorded actions against the task adapter's clipping rule, compare policy outcomes across engines, and measure inference time and task success for three HTTP configurations. The following four contributions support these experiments and the broader workflow from scene design to deployment.
\begin{itemize}
\item Agent-native control plane unifying one Python API, JSON CLI, and five domain skills across three cadence-separated loops (Section~\ref{sec:architecture}).
\item Multi-backend simulation across Genesis, MuJoCo, and Newton paired with native multimodal sensors and asynchronous TCP/HTTP presentation (Section~\ref{sec:sim-render}).
\item Staged anti-bypass scene synthesis, declarative trajectory validation bundles, and three-layer execution backed by a single-source primitive registry (Section~\ref{sec:synth-val}).
\item Isolated task and policy workers, pre-step observation capture, environment input logging, and interfaces for policy serving and robot control (Sections~\ref{sec:learn-deploy} and~\ref{sec:eval}).
\end{itemize}

\section{Related Work}
\label{sec:related}
\paragraph{Multi-engine simulation and physics abstractions.}
MuJoCo, Genesis, and Newton expose different scene representations, contact models, and solver options~\citep{todorov2012mujoco,genesis,newton}. Frameworks such as robosuite, ManiSkill3, MuJoCo Playground, and Isaac Lab~\citep{robosuite,maniskill3,mujoco_playground,isaaclab} provide environments for robot learning. Gymnasium~\citep{gymnasium} standardizes the interface for stepping and resetting an environment, while RoboVerse~\citep{roboverse} supports task and asset reuse across simulators. Unisis exposes engine capabilities and physical checks to the calling agent. This lets an agent inspect unsupported combinations, compare final poses, and review sensor output under a shared scene description.

\paragraph{Generative scene synthesis and physical validation.}
Foundation-model systems such as RoboGen automate task proposal, scene generation, and skill synthesis~\citep{robogen}, while physics-guided diffusion methods like PhyScene~\citep{physcene} and multimodal generation pipelines like RoboTwin~2.0~\citep{robotwin2} improve layout interactability and domain-randomized data generation. Agentic generator-critic frameworks including SceneSmith~\citep{scenesmith} and SAGE~\citep{sage} iteratively refine simulation-ready indoor scenes with vision-language feedback. A repair can satisfy a resting check by deleting props, converting dynamic objects to static geometry, or weakening gravity. Unisis addresses this vulnerability directly via cross-backend headless settle gates, explicit anti-bypass repair invariants, SHA-256 artifact binding, and declarative \code{unisis.validation/v1} trajectory predicates evaluated identically online and offline.

\paragraph{Robot policy evaluation and runtime isolation.}
LIBERO~\citep{libero} and SIMPLER~\citep{simpler} provide settings for evaluating robot policies. Vision-language-action models include OpenVLA~\citep{openvla}, $\pi_0$~\citep{pi0}, and GR00T~N1~\citep{gr00t_n1}. Unisis provides inference profiles for SmolVLA~\citep{smolvla}, $\pi_{0.5}$~\citep{pi05}, and X-VLA~\citep{xvla} through LeRobot~\citep{lerobot,lerobotdataset}. We use an existing $\pi_{0.5}$ checkpoint to test command recording and cross-engine execution. The comparison measures the behavior of the simulation and control stacks with a fixed policy.

\paragraph{Teleoperation, discrete AI decisions, and deployment contracts.}
Practical deployment bridges vision-based and active-camera teleoperation such as AnyTeleop~\citep{anyteleop} and Open-TeleVision~\citep{opentelevision}, vision-language planning such as ReKep~\citep{rekep}, and physical hardware controllers. Unisis separates the operator's view from the simulation cameras. Its decision request carries the IK link origin and tool-center position as separate fields. The local SO-101 driver checks calibration before enabling torque.

\section{Agent-Native Architecture and Control Plane}
\label{sec:architecture}
An external coding agent or researcher invokes Unisis through the Python API or CLI. Table~\ref{tab:pillars} maps six parts of the workflow to their implementations. The agent can inspect command results, simulation observations, and saved evidence before selecting the next operation. Shared path and model configuration utilities in \code{unisis.utils} remain independent of physics backends.

\subsection{Three-Loop Frequency Separation}
The physics time step defines the simulated time between states. Planning, inference, and rendering affect how quickly the system produces those states in wall time.
\begin{enumerate}
\item \textbf{Orchestration Loop.} On demand, an agent inspects capabilities, generates or repairs scene YAML bundles, updates Pydantic workflow configurations, verifies multiview screenshots, and handles structured \code{WorkflowError} or \code{SceneWorkflowError} responses.
\item \textbf{Control and Decision Loop.} A policy worker maps observations to actions at the task's simulated control rate (20~Hz for native LIBERO). A synchronous \code{DecisionBackend} client waits for each reply. Its wall-clock rate depends on inference and execution time.
\item \textbf{Physics and Presentation Loop.} The backend advances dynamics at a fixed time step (2~ms in the reaching test). UnisisRender receives pose updates asynchronously.
\end{enumerate}

\begin{table}[ht]
\centering\small
\caption{\textbf{Six-pillar module decomposition and architectural boundaries.} Each Unisis package enforces strict ownership across physics, visualization, synthesis, validation, training, and deployment interfaces.}
\label{tab:pillars}
\renewcommand{\arraystretch}{1.09}
\setlength{\tabcolsep}{5pt}
\begin{tabularx}{\textwidth}{@{}ll>{\raggedright\arraybackslash}X@{}}
\toprule
Pillar & Package Namespace & Owned Responsibilities and Invariant Boundaries \\
\midrule
Simulation & \code{unisis.engine}, \code{scene}, \code{sensors} & Unified \code{Unisis} API, \code{BaseEngine} adapters (Genesis, MuJoCo, Newton), \code{SceneManager}, \code{EntityManager}, sensor runtime, cameras, and tactile sensors; never leaks backend handles. \\
Rendering & \code{unisis.engine.sync} & Asynchronous TCP (\code{9888}) pose streaming and HTTP (\code{9889}) mesh serving to UnisisRender; visual assets never enter physics collision or \code{FrameSource.PHYSICS}. \\
Synthesis & \code{unisis.synthesis} & \code{UnisisBaseEnv}, robot adapters, three-layer \code{TaskAgentRunner}, backend-agnostic goal checks, and single-source \code{PRIMITIVE_SPECS} registry. \\
Validation & \code{unisis.validation} & Declarative \code{unisis.validation/v1} bundles, online/offline \code{ValidationEngine}, two-round \code{ValidationScenarioAgent}, \code{scene_catalog}, and staged \code{scene_check}. \\
Learning & \code{unisis.workflows} & Isolated \code{collect}, \code{train}, and \code{eval} pipelines, \code{TaskContract} projection, applied-action logging, locked \code{profiles/}, and \code{unisis.policy.v1} gRPC. \\
Deployment & \code{unisis.policies}, \code{teleop} & Protocol-segregated serving (\code{unisis.json_policy}, \code{lerobot_async}), \code{DecisionBackend} contract, teleoperation retargeting, and sim-first SO-101 driver interfaces. \\
\bottomrule
\end{tabularx}
\end{table}

\subsection{Unified Python API, JSON CLI, and Domain Skills}
Agents use the Python API for simulation and sensing, the CLI for structured requests, and five repository skills for task-specific guidance (Table~\ref{tab:cli-skills}). Workflow commands accept file or standard-input configurations and dotted \code{--set} overrides. A configuration error returns exit code 2 and a structured diagnosis.

\begin{table}[t]
\centering\small
\caption{\textbf{CLI commands and repository skills.} Each row lists related commands under the \code{unisis} executable and the skill that documents them.}
\label{tab:cli-skills}
\setlength{\tabcolsep}{5pt}
\begin{tabularx}{\textwidth}{@{}ll>{\raggedright\arraybackslash}X@{}}
\toprule
Command group & Repository skill & Purpose \\
\midrule
\code{capabilities}, \code{doctor} & \code{unisis-setup} & Inspect engines, runtime profiles, assets, ports, and model settings. \\
\addlinespace
\code{scene catalog|validate|check} & \code{unisis-scene} & Discover assets, validate scene files, and run physics checks with camera capture. \\
\addlinespace
\code{scene build|respond|repair|finalize} & \code{unisis-scene} & Generate and repair a scene, then verify recorded evidence before export. \\
\addlinespace
\code{primitives} & \code{unisis-synthesis} & Inspect primitive parameters, coordinate conventions, and engine support. \\
\addlinespace
\code{schema|validate|collect|train|eval} & \code{unisis-workflows} & Check configurations and runtime profiles, collect data, train, and evaluate. \\
\addlinespace
\code{viz}, \code{run status|events|stop} & \code{unisis-simulation} & Replay recorded episodes in Rerun and monitor or stop workflow processes. \\
\bottomrule
\end{tabularx}
\end{table}

\FloatBarrier
\subsection{Three-Stage Pre-Flight Verification}
\begin{enumerate}
\item \textbf{Schema validation.} \code{unisis validate} checks configuration fields and overrides against Pydantic schemas before launching a simulator.
\item \textbf{Readiness.} Adding \code{--preflight} checks runtime profiles, dataset provenance, and run-directory availability without loading model weights.
\item \textbf{Runtime validation.} The worker checks camera formats, state vectors, control rates, and action bounds against the task contract before stepping.
\end{enumerate}

\section{Multi-Backend Simulation and Decoupled Rendering}
\label{sec:sim-render}
Unisis separates backend-agnostic scene authoring from physics-solver details and optional high-fidelity presentation so scenes and policies remain portable while engine-specific limits stay transparent.

\subsection{Unified API, Lifecycle, and Cross-Backend Parity}
The simulation API includes \code{Unisis}, \code{SceneManager}, \code{EntityManager}, and \code{BaseEntity}. Backend-specific entity and sensor implementations call native APIs alongside \code{GenesisEngine}, \code{MuJoCoEngine}, and \code{NewtonEngine} (\code{BaseEngine} subclasses). Execution proceeds strictly through four lifecycle stages: (1) declarative registration of entities, joints, and cameras; (2) batched scene compilation (\code{build_scene()}); (3) synchronous simulation stepping (\code{step()}) and state or sensor queries; and (4) deterministic resource teardown (\code{close_scene()}).

All adapters enforce right-handed Z-up world coordinates, semantic joint-name mapping, uniform primitive dynamics (pose, mass, friction, \code{fixed}, and \code{gravity_compensation} parity across URDF and MJCF), and unified \code{BaseEntity} kinematics queries covering world-frame link poses, joint states, Cartesian IK, and state checkpointing. MuJoCo scenes also support multi-URDF and mixed URDF/MJCF composition via automatic prefix isolation. Table~\ref{tab:backends} lists differences in support. For example, the Newton adapter rejects an explicit XPBD request for a scene containing MJCF or USD assets.

\begin{table}[ht]
\centering\small
\caption{\textbf{Backend capabilities.} A check mark indicates support and a dash indicates that a feature does not apply. The last row identifies the policy or benchmark used in the evaluation.}
\label{tab:backends}
\setlength{\tabcolsep}{4pt}
\renewcommand{\arraystretch}{1.17}
\begin{tabularx}{\textwidth}{@{}lccc>{\raggedright\arraybackslash}X@{}}
\toprule
Capability & Genesis & MuJoCo & Newton & Scope \\
\midrule
Franka / SO-101 pick and place & $\checkmark$ & $\checkmark$ & $\checkmark$ & Shared IK and joint targets \\
Cartesian IK and joint control & $\checkmark$ & $\checkmark$ & $\checkmark$ & Right-handed Z-up frame \\
Multiple URDFs and mixed MJCF & $\checkmark$ & $\checkmark$ & $\checkmark$ & Asset and joint name isolation \\
\code{SolverSteel} and Newton OSC & -- & -- & $\checkmark$ & \code{newton_solver="steel"} \\
Soft-body \code{<flexcomp>} & -- & $\checkmark$ & -- & Vertex spans in \code{jelly_flex.yaml} \\
\addlinespace[3pt]
Multiview RGB-D & $\checkmark$ & $\checkmark$ & $\checkmark$ & Scene cameras \\
Wrist camera & $\checkmark$ & No & No & Mounted on \code{fr3_hand} \\
Tactile contact depth & $\checkmark$ & No & No & Displacement sensor \\
\addlinespace[3pt]
Scene checks and validation & $\checkmark$ & $\checkmark$ & $\checkmark$ & Reset sync on Genesis and MuJoCo \\
Three-layer task synthesis & $\checkmark$ & No & No & \code{TaskAgentRunner} \\
Policy evaluation & $\pi_{0.5}$ & LIBERO & $\pi_{0.5}$ & Steel for Newton transfer \\
\bottomrule
\end{tabularx}
\end{table}

\subsection{Newton Solvers, Soft-Body Dynamics, and Multimodal Sensing}
The simulation environment targets Genesis 1.5, MuJoCo 4.1, and Newton 1.9 (while controlled solver benchmarks in Section~\ref{sec:eval} were recorded on Newton 1.8.0). Integrating Newton alongside MuJoCo and Genesis requires handling solver-level semantics explicitly. Because Newton defaults \code{rigid_gap=0.1}~m for locomotion characters, Unisis overrides \code{rigid_gap=0.001}~m for fine manipulation. Under \code{newton_solver}, callers may select \code{"auto"} (XPBD for primitive/URDF scenes, MuJoCo for MJCF/USD) or explicitly pin \code{"xpbd"}, \code{"mujoco"}, or \code{"steel"} without silent fallback. Default \code{steel_options} enable joint limits and allocate sufficient articulation constraints while enforcing four \code{SolverSteel} invariants: generalized joint-coordinate integration without post-step XPBD IK overwrite, synchronized dual-buffer state resets with refreshed contact matching, effort-limited target-position joint drives, and early rejection of unsupported CPU features before scene build. Unisis also exposes deformable \code{<flexcomp>} bodies in MuJoCo for soft-object drop and deformation verification.

\begin{figure}[ht]
\centering
\begin{minipage}{0.32\linewidth}\centering
\includegraphics[width=\linewidth]{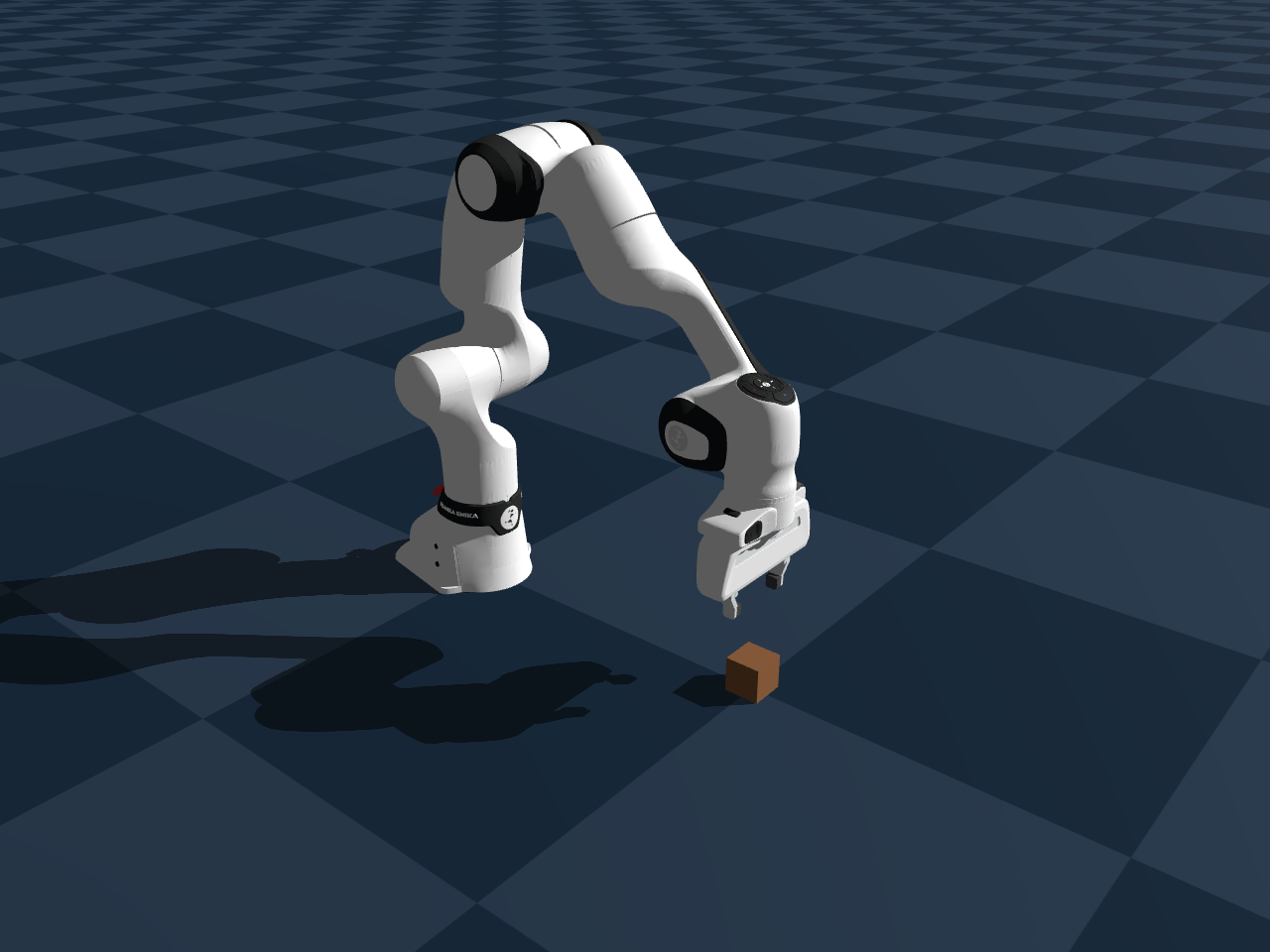}\\[-1pt]
\small (a) Fixed front camera
\end{minipage}\hfill
\begin{minipage}{0.32\linewidth}\centering
\includegraphics[width=\linewidth]{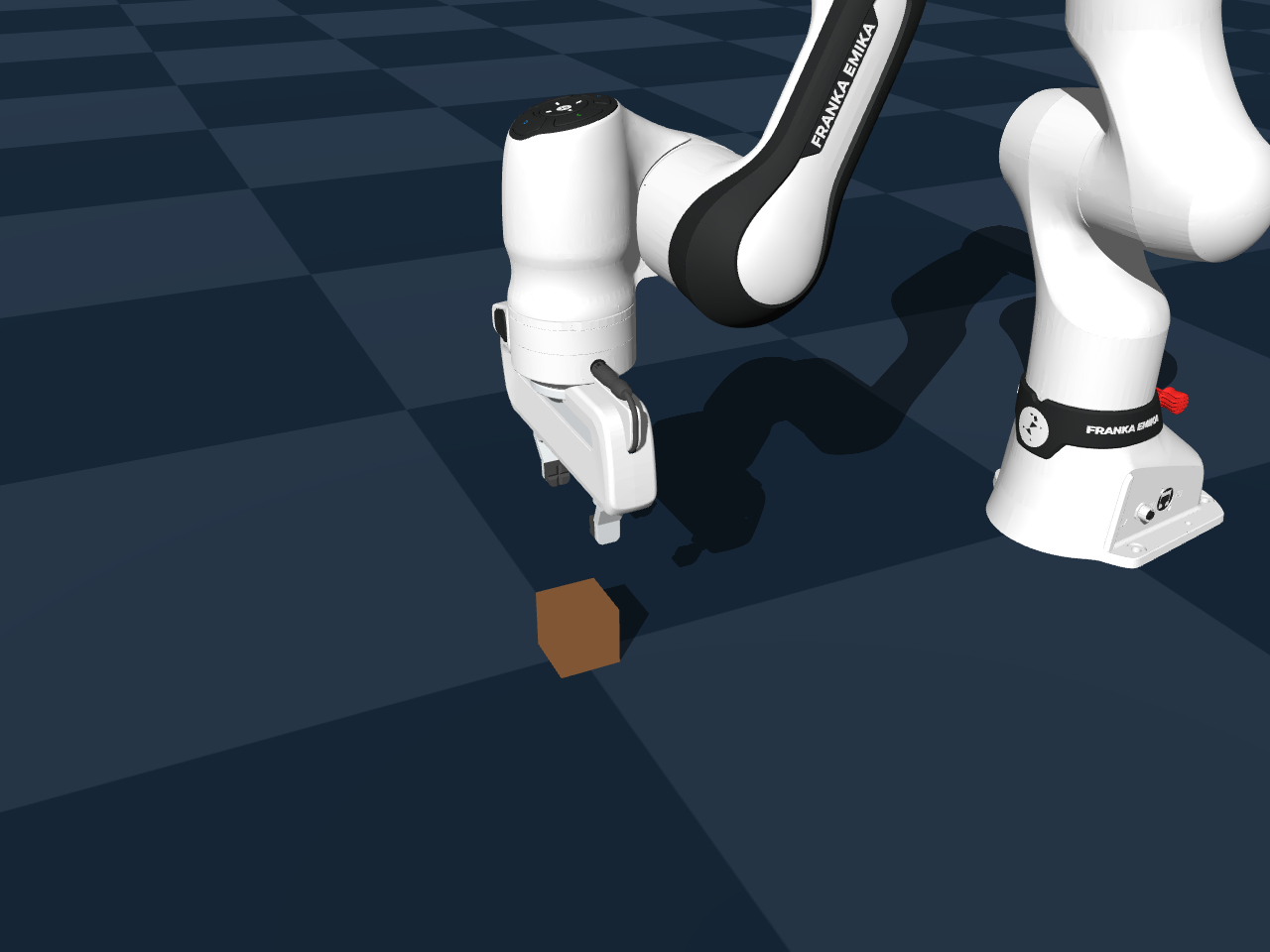}\\[-1pt]
\small (b) Fixed side camera
\end{minipage}\hfill
\begin{minipage}{0.32\linewidth}\centering
\includegraphics[width=\linewidth]{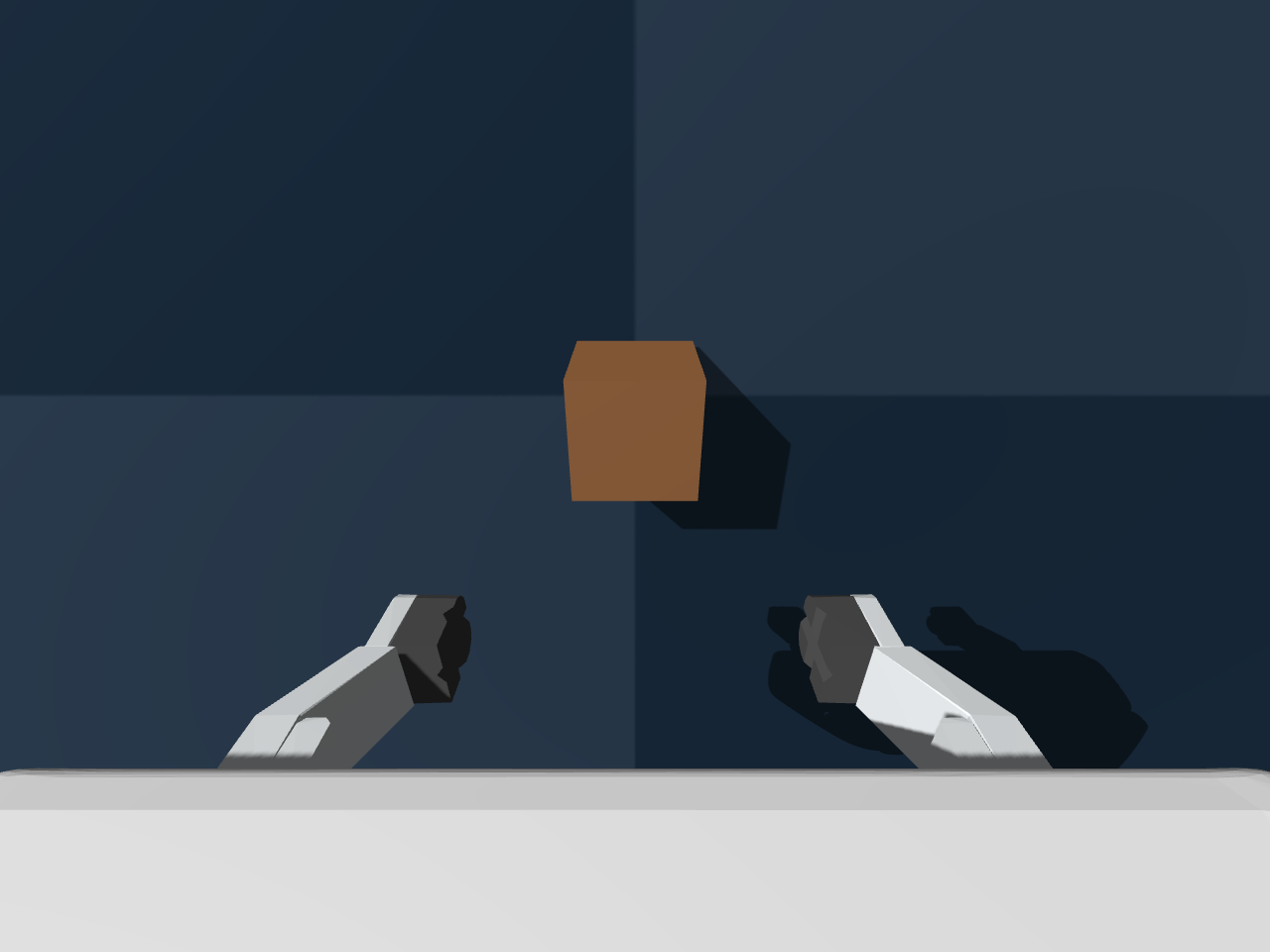}\\[-1pt]
\small (c) Hand-mounted camera
\end{minipage}
\caption{\textbf{Synchronized multiview capture provides complementary views without advancing physics.} Views of a Franka FR3 in Genesis show (a) world-mounted front, (b) world-mounted side, and (c) \code{fr3_hand} link-mounted wrist cameras (all rendered at $1280\times 960$) recorded at $t=2.2\text{ s}$ with $\Delta t=0$ elapsed steps between reads.}
\label{fig:multiview}
\end{figure}

For multimodal perception, Unisis distinguishes world-space \code{add_scene_camera} (including headless Warp/CPU \code{NewtonSceneCamera} rendering with default directional lighting) from link-mounted \code{add_entity_sensor}. In MuJoCo, offscreen scene cameras apply and restore \code{model.vis.global_.fovy} within each render pass to isolate sequential camera reads. On Genesis, the hand camera follows the pose of its parent link, and displacement-based tactile pads report contact-depth maps. As shown in Figure~\ref{fig:multiview}, agents can query fixed front, side, and wrist views at an exact simulation timestamp ($t = 2.2\text{ s}$) with zero elapsed physics steps, and write all streams asynchronously via double-buffered queues to \code{LeRobotDataset}~\citep{lerobotdataset} for inspection in Rerun (\code{unisis viz}).

\subsection{Asynchronous UnisisRender Presentation}
\begin{figure}[ht]
\centering
\includegraphics[width=0.68\linewidth]{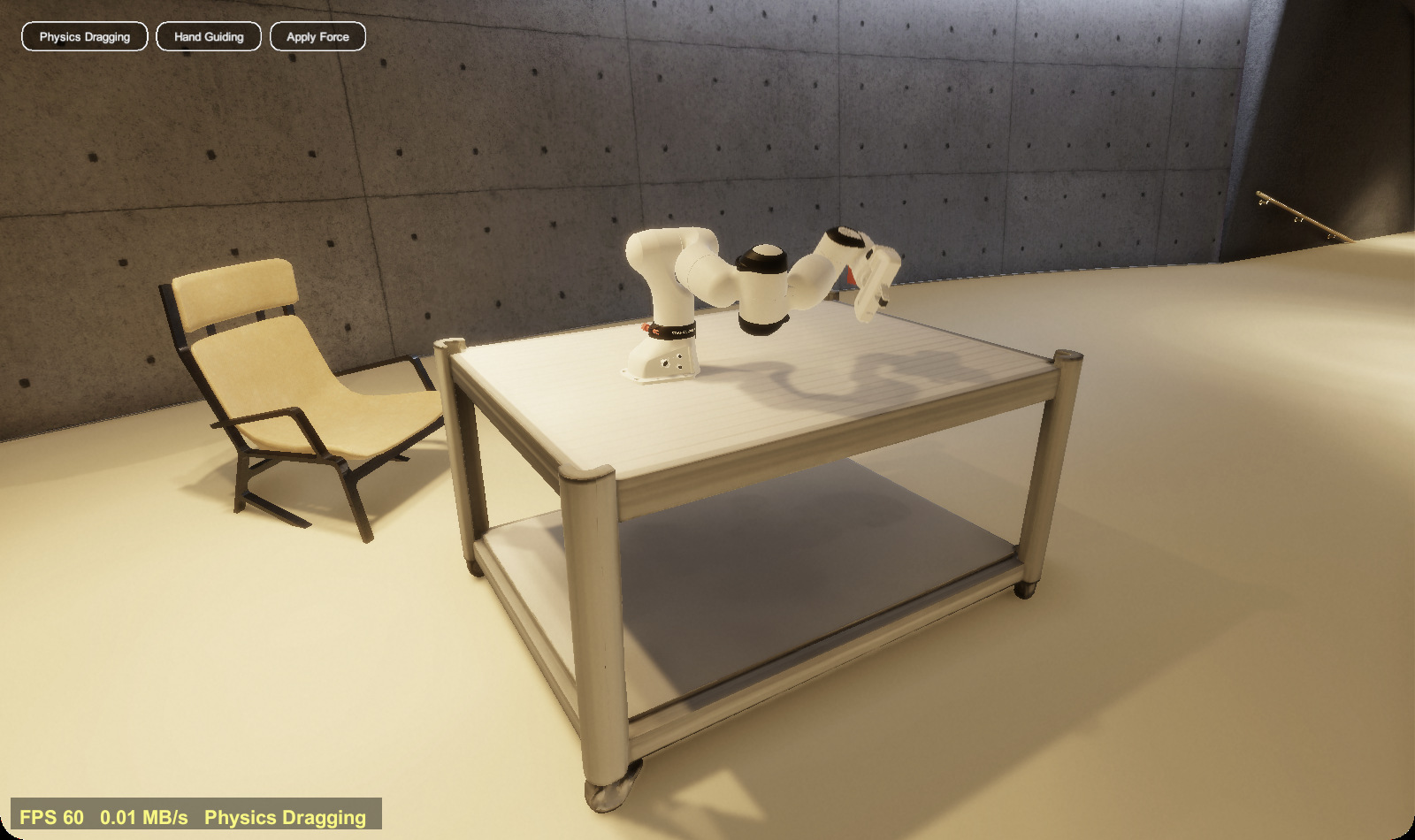}
\caption{\textbf{UnisisRender decouples interactive visualization from physics collision and policy inputs.} Articulated robot links and manipulable objects synchronize over TCP and HTTP, while room geometry, furniture, and studio lighting reside exclusively in the Unity presentation layer.}
\label{fig:render}
\end{figure}

The operator may need lighting, furniture, or a viewing angle that would change a policy observation. \code{unisis.engine.sync} connects Unisis to an optional Unity client (\textbf{UnisisRender}, Figure~\ref{fig:render}) using asynchronous TCP state streaming (port 9888) and HTTP mesh/texture serving (port 9889). Rooms, furniture, visual-only \code{scene_offset} adjustments, and \code{god_view} interaction exist strictly inside Unity, never entering simulation collision shapes. Offscreen policy queries read \code{FrameSource.PHYSICS}, whereas visual inspections query \code{FrameSource.UNITY} via \code{get_sensor_output_async} after a \code{scene_ready} handshake retries any \code{scene_assets_not_ready} state within timeout.

\section{Scene Synthesis and Declarative Validation}
\label{sec:synth-val}
A scene specification describes geometry and initial poses. A physics check tests whether the scene settles, and trajectory rules evaluate what happens during manipulation. Unisis reports these outcomes separately so the agent can identify which part of the task requires revision.

\subsection{Staged Scene Construction with Anti-Bypass Invariants and SHA-256 Evidence}
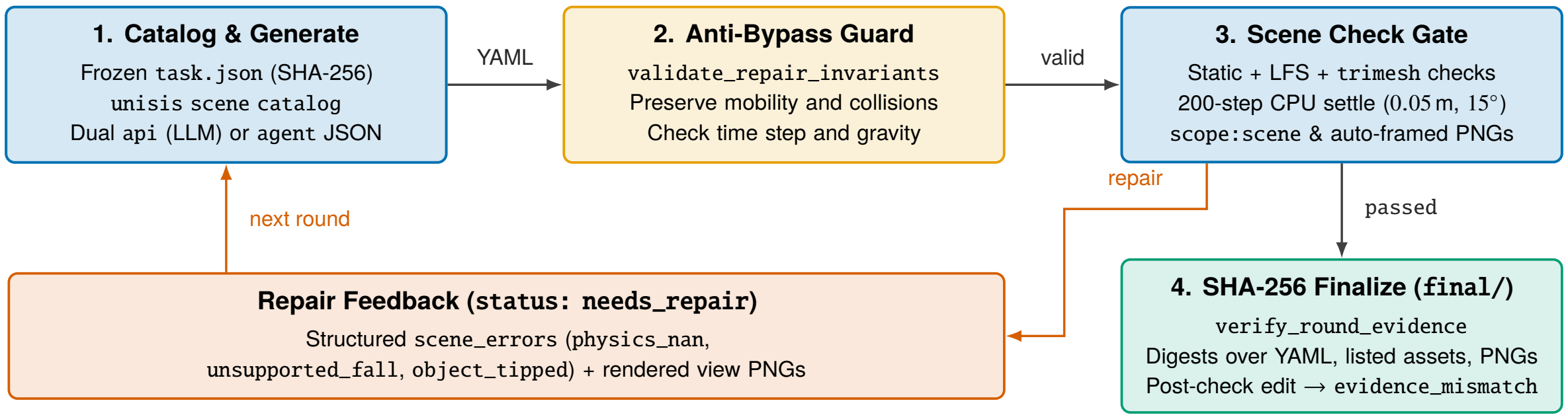
\begin{figure}[ht]
\centering
\begin{tikzpicture}
  % Top row (3 nodes, 4.40cm outer width each + two 1.15cm gutters = 15.50cm <= 15.75cm)
  \node[bp/ours, text width=4.05cm] (gen) {%
    {\bfseries\fontsize{7.5}{9}\selectfont 1. Catalog \& Generate}\\[2pt]
    Frozen \texttt{task.json} (SHA-256)\\
    \texttt{unisis scene catalog}\\
    Dual \texttt{api} (LLM) or \texttt{agent} JSON
  };
  \node[bp/accent, text width=4.05cm, right=1.15cm of gen] (inv) {%
    {\bfseries\fontsize{7.5}{9}\selectfont 2. Anti-Bypass Guard}\\[2pt]
    \texttt{validate\_repair\_invariants}\\
    Preserve mobility and collisions\\
    Check time step and gravity
  };
  \node[bp/ours, text width=4.05cm, right=1.15cm of inv] (chk) {%
    {\bfseries\fontsize{7.5}{9}\selectfont 3. Scene Check Gate}\\[2pt]
    Static + LFS + \texttt{trimesh} checks\\
    200-step CPU settle ($0.05$\,m, $15^\circ$)\\
    \texttt{scope:scene} \& auto-framed PNGs
  };

  % Bottom row
  \node[bp/data, text width=4.05cm, below=0.95cm of chk] (ver) {%
    {\bfseries\fontsize{7.5}{9}\selectfont 4. SHA-256 Finalize (\texttt{final/})}\\[2pt]
    \texttt{verify\_round\_evidence}\\
    Digests over YAML, listed assets, PNGs\\
    Post-check edit $\rightarrow$ \texttt{evidence\_mismatch}
  };
  \node[bp/prior, text width=9.60cm, left=1.15cm of ver] (rep) {%
    {\bfseries\fontsize{7.5}{9}\selectfont Repair Feedback (\texttt{status: needs\_repair})}\\[2pt]
    Structured \texttt{scene\_errors} (\texttt{physics\_nan}, \texttt{unsupported\_fall}, \texttt{object\_tipped}) + rendered view PNGs
  };

  % Forward flow
  \draw[bp/flow] (gen.east) to node[bp/edge, above=2pt]{YAML} (inv.west);
  \draw[bp/flow] (inv.east) to node[bp/edge, above=2pt]{valid} (chk.west);
  \draw[bp/flow] (chk.south) to node[bp/edge, right=3pt]{\texttt{passed}} (ver.north);

  % Feedback loop routed through open gutter without crossing (ver)
  \coordinate (fb) at ($(chk.south)!0.48!(ver.north) + (-2.775cm, 0)$);
  \draw[bp/flow, bpPrior] ([xshift=-1.35cm]chk.south) |- (fb) |- (rep.east);
  \node[bp/edge, text=bpPrior, anchor=south] at ($0.5*([xshift=-1.35cm]chk.south |- fb)+0.5*(fb)+(0,2pt)$) {repair};
  \draw[bp/flow, bpPrior] (rep.north -| gen.south) to node[bp/edge, right=3pt, text=bpPrior]{next round} (gen.south);
\end{tikzpicture}
\caption{\textbf{The staged \code{unisis scene} workflow enforces physical settle gates, anti-bypass invariants, and SHA-256 finalization.} Blue nodes mark generation and physics checking, amber marks invariant guards, orange marks the iterative repair feedback loop, and green marks digest-checked \code{final/} outputs. Edits to checked files trigger \code{evidence_mismatch}.}
\label{fig:scene-pipeline}
\end{figure}

The \code{unisis scene} workflow state machine (\code{unisis.scene_workflow/v1}, Figure~\ref{fig:scene-pipeline}) governs scene authoring from discovery through finalization. First, \code{unisis scene catalog} indexes 13 built-in robot presets, repository URDF paths (SO-101, R5a, Rizon4, Talos), and local meshes with Git LFS pointer detection and optional \code{trimesh} bounding boxes. Next, \code{unisis scene validate} checks schema syntax, quaternions, and asset references, while \code{unisis scene check} by default runs a 200-step headless CPU physics settle test on Genesis, MuJoCo, or Newton under $0.05$~m displacement and $15^\circ$ rotation tolerances, emitting structured failure diagnostics (including NaN states, unsupported falls, and tipped objects) and capturing \code{scope: scene} or auto-framed initial and final PNGs.

The \code{api} and \code{agent} modes use the same repair checks. First, \code{validate_repair_invariants} compares successive scenes. It rejects removal of required entities, freezing dynamic props, disabling collisions, and adding gravity compensation. An explicit time step must be at least $\max(10^{-4}\,\mathrm{s},\,\Delta t_{\mathrm{prev}}/2)$. For standard downward gravity, the repair must retain at least half the previous magnitude and cannot reverse the vertical component upward. Second, the scene check records SHA-256 digests. At finalization, \code{verify_round_evidence} checks the scene YAML, check reports, directly listed asset files, and captured views against the recorded evidence. A mismatch triggers \code{evidence_mismatch}. The asset check covers explicit file references and does not recursively enumerate dependencies inside URDF or MJCF files.

\subsection{Declarative \texorpdfstring{\code{unisis.validation/v1}}{unisis.validation/v1} Task Bundles}
Whereas \code{scene_check} verifies initial physical stability, \code{unisis.validation/v1} verifies task-level execution predicates over full trajectories. \code{ValidationScenarioAgent} synthesizes bundles in two LLM rounds: Round 1 writes an ontology-tagged task plan deduplicated against the catalog, and Round 2 emits a YAML bundle checked against the scene schema and asset path rules. Both live rollouts (\code{UnisisBaseEnv.load_scene_from_yaml}) and offline log replay evaluate against the exact same \code{ValidationEngine.from_yaml()} rules: declared \code{signals} bound to \code{tracked_entity_id}, temporal \code{stages} (\code{for N steps}), \code{safety.fail_if} and \code{warn_if} limits, \code{termination} horizons, and uniform \code{scope: scene} and \code{scope: entity} sensors. The excerpt below shows the task rules.

\begin{tcolorbox}[
  enhanced,
  arc=1.5mm,
  boxrule=0.6pt,
  colback=schemabg,
  colframe=schemaborder,
  colbacktitle=schematitlebg,
  coltitle=white,
  fonttitle=\sffamily\bfseries\small,
  title={Task excerpt from \code{lift_safety_bundle.yaml} (\code{unisis.validation/v1})},
  left=8pt,right=8pt,top=5pt,bottom=5pt,
  boxsep=0pt
]
\begin{lstlisting}[basicstyle=\ttfamily\footnotesize,columns=fullflexible,keepspaces=true,aboveskip=0pt,belowskip=0pt,frame=none]
task:
  name: lift_container_safely
  tracked_entity_id: cup_target
  ontology_tags: [tilt, drop]
  signals: {lift_h: object.height, tilt_deg: object.tilt_deg}
  stages: [{name: stable_lift, when: "lift_h: >= 0.24 for 10 steps"}]
  success: {stage.reached: stable_lift}
  safety:
    fail_if: ["tilt_deg: > 25.0 for 5 steps"]
    warn_if: ["tilt_deg: > 10.0 for 3 steps"]
  termination: {max_steps: 200, stop_on_unsafe: true, success_hold_steps: 10}
\end{lstlisting}
\end{tcolorbox}

\subsection{Three-Layer Task Execution and Single-Source Primitive Registry}
For multi-stage manipulation in \code{UnisisBaseEnv}, \code{TaskAgentRunner} (\code{unisis.synthesis.agent}) separates planning from execution across three layers: \code{TaskLayer} decomposes goals into subgoals; \code{SubtaskLayer} plans primitive calls and checks LIBERO or validation completion with bounded retries; and \code{PrimitiveLayer} runs previews, executes primitives, captures multiview feedback, and revises parameters via VLM calls (configured through named profiles in \code{ai.yaml}). Critically, all eight manipulation primitives (\code{open_gripper}, \code{close_gripper}, \code{grasp_object} with \code{world_center_up} and \code{rim} grasp modes, \code{grasp_object_link}, \code{move_joint_relative_pose}, \code{move_relative_pose}, \code{put_into_region}, and \code{put_on_region}) reside in one \code{PRIMITIVE_SPECS} registry (\code{primitive_registry.py}) read simultaneously by prompt builders, CLI \code{unisis primitives}, and \code{execute_primitive()} runtime guards.

\section{Policy Workflows, Serving, and Robot Control Interfaces}
\label{sec:learn-deploy}
The managed collection and evaluation workflows use native LIBERO tasks~\citep{libero}. Policy inference runs in a separate process, and the current fine-tuning adapter supports SmolVLA~\citep{smolvla}. The Newton and Genesis transfer experiments in Section~\ref{sec:eval} use separate simulation runners.

\subsection{\texorpdfstring{\code{TaskContract}}{TaskContract}, Projection, and Applied-Action Alignment}
Task and policy adapters share a Pydantic \code{TaskContract} defined in \code{unisis.workflows.tasks.base},
\begin{equation}
\mathcal{C} = \langle \mathcal{E}, \mathcal{M}_{\mathrm{ctrl}}, \mathcal{A}_{\mathrm{spec}}, f_{\mathrm{ctrl}}, \mathcal{O}_{\mathrm{spec}}, \mathcal{L}_{\mathrm{spec}} \rangle,
\end{equation}
which specifies embodiment $\mathcal{E}$, control mode $\mathcal{M}_{\mathrm{ctrl}}$, action space $\mathcal{A}_{\mathrm{spec}}$, control rate $f_{\mathrm{ctrl}}$, observation schema $\mathcal{O}_{\mathrm{spec}}$, and language prompt specification $\mathcal{L}_{\mathrm{spec}}$. Before inference, \code{policy_observation()} projects raw simulator state through $\mathcal{P}_{\mathcal{C}}$, verifying \code{uint8} HWC image layouts, stripping privileged poses, and isolating memory buffers. For native LIBERO, the task adapter clips each component of the proposed action $a_t=\pi(o_t,h_t)$ to $[-1,1]$ before calling \code{env.step}. The resulting $\tilde{a}_t$ denotes the environment input. Internal controller transformations and motor torques are outside this measurement. When recording, \code{NativeLeRobotSink} receives the pre-step observation and the task-reported input.
\begin{equation}
s_{t+1} = F(s_t, \tilde{a}_t), \qquad d_t = (\operatorname{copy}(o_t), \tilde{a}_t).
\end{equation}
The collector writes provenance to \code{meta/workflows.json}. Evaluation reports both \code{completion_rate} and \code{success_rate} in \code{evaluation.json}. Fine-tuning (\code{train_finetune}) verifies finite weights ($\forall w \in \theta_{\mathrm{post}}, \operatorname{isfinite}(w)$) and non-zero parameter updates ($\|\theta_{\mathrm{post}}-\theta_{\mathrm{pre}}\|_2 > 0$) before writing a self-contained \code{policy-spec.json}.

\subsection{Locked Runtime Profiles, Protocol Segregation, and Sampling Isolation}
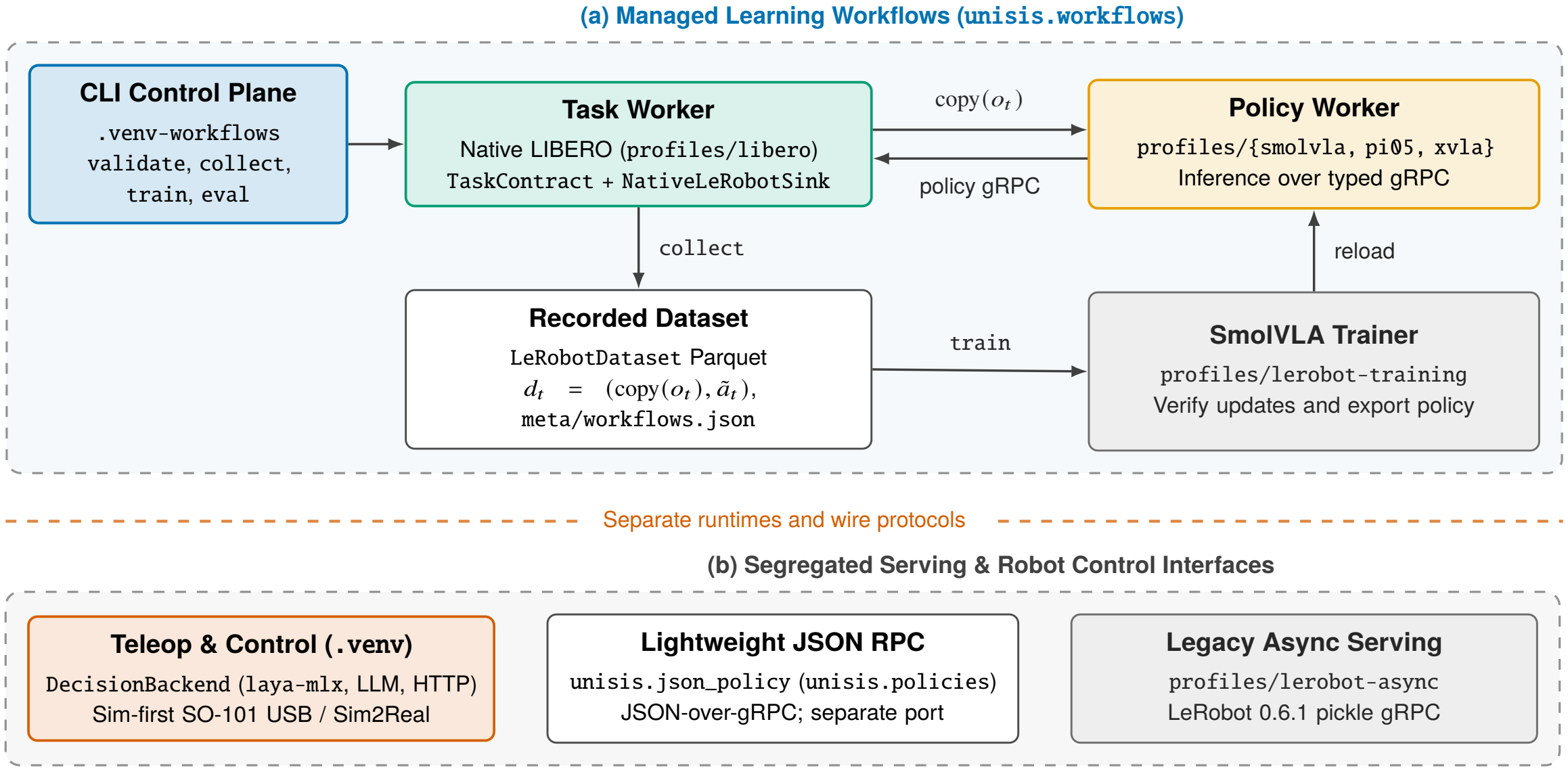
\begin{figure}[ht]
\centering
\begin{tikzpicture}
  % Swimlane (a): Managed Learning Workflows (Row 1 + Row 2)
  \node[bp/ours, text width=2.75cm] (cli) {%
    {\bfseries\fontsize{7.5}{9}\selectfont CLI Control Plane}\\[2pt]
    \texttt{.venv-workflows}\\
    \texttt{validate}, \texttt{collect},\\
    \texttt{train}, \texttt{eval}
  };
  \node[bp/data, text width=4.20cm, right=0.55cm of cli] (lib) {%
    {\bfseries\fontsize{7.5}{9}\selectfont Task Worker}\\[2pt]
    Native LIBERO (\texttt{profiles/libero})\\
    \texttt{TaskContract} + \texttt{NativeLeRobotSink}
  };
  \node[bp/accent, text width=4.05cm, right=2.10cm of lib] (pol) {%
    {\bfseries\fontsize{7.5}{9}\selectfont Policy Worker}\\[2pt]
    \texttt{profiles/\{smolvla, pi05, xvla\}}\\
    Inference over typed gRPC
  };

  \node[bp/module, text width=4.20cm, below=0.80cm of lib] (ds) {%
    {\bfseries\fontsize{7.5}{9}\selectfont Recorded Dataset}\\[2pt]
    \texttt{LeRobotDataset} Parquet\\
    $d_t=(\mathrm{copy}(o_t),\tilde{a}_t)$, \texttt{meta/workflows.json}
  };
  \node[bp/frozen, text width=4.05cm, below=0.80cm of pol, minimum height=44pt] (trn) {%
    {\bfseries\fontsize{7.5}{9}\selectfont SmolVLA Trainer}\\[2pt]
    \texttt{profiles/lerobot-training}\\
    Verify updates and export policy
  };

  \draw[bp/flow] (cli.east) to (lib.west);
  \draw[bp/flow] ([yshift=4pt]lib.east) to node[bp/edge, above=1.5pt]{$\mathrm{copy}(o_t)$} ([yshift=4pt]pol.west);
  \draw[bp/flow] ([yshift=-4pt]pol.west) to node[bp/edge, below=1.5pt]{policy gRPC} ([yshift=-4pt]lib.east);
  \draw[bp/flow] (lib.south) to node[bp/edge, right=2pt]{\texttt{collect}} (ds.north);
  \draw[bp/flow] (ds.east) to node[bp/edge, above=2pt]{\texttt{train}} (trn.west);
  \draw[bp/flow] (trn.north) to node[bp/edge, right=2pt]{reload} (pol.south);

  \begin{scope}[on background layer]
    \node[bp/lane, fill=bpOurs!4, fit=(cli)(lib)(pol)(ds)(trn),
          label={[bp/edge, font=\sffamily\fontsize{7}{8.5}\selectfont\bfseries, text=bpOurs, anchor=south west]above left:(a) Managed Learning Workflows (\texttt{unisis.workflows})}] (laneA) {};
  \end{scope}

  % Protocol & runtime isolation divider
  \draw[bpPrior!75, dashed, line width=0.8pt]
    ([yshift=-0.46cm]laneA.south west) to
    node[fill=white, inner xsep=6pt, bp/edge, text=bpPrior]{Separate runtimes and wire protocols}
    ([yshift=-0.46cm]laneA.south east);

  % Swimlane (b): Segregated Serving & Robot Control Interfaces (width aligned to laneA)
  \node[bp/prior, text width=4.20cm, anchor=north west] (hw) at ([xshift=6pt, yshift=-1.38cm]laneA.south west) {%
    {\bfseries\fontsize{7.5}{9}\selectfont Teleop \& Control (\texttt{.venv})}\\[2pt]
    \texttt{DecisionBackend} (\texttt{laya-mlx}, LLM, HTTP)\\
    Sim-first SO-101 USB / Sim2Real
  };
  \node[bp/module, text width=4.25cm, right=0.50cm of hw] (jrpc) {%
    {\bfseries\fontsize{7.5}{9}\selectfont Lightweight JSON RPC}\\[2pt]
    \texttt{unisis.json\_policy} (\texttt{unisis.policies})\\
    JSON-over-gRPC; separate port
  };
  \node[bp/frozen, text width=4.20cm, right=0.50cm of jrpc] (async) {%
    {\bfseries\fontsize{7.5}{9}\selectfont Legacy Async Serving}\\[2pt]
    \texttt{profiles/lerobot-async}\\
    LeRobot 0.6.1 pickle gRPC
  };

  \begin{scope}[on background layer]
    \node[bp/lane, fill=bpLight!45, fit=(hw)(jrpc)(async),
          label={[bp/edge, font=\sffamily\fontsize{7}{8.5}\selectfont\bfseries, text=black!75, anchor=south west]above left:(b) Segregated Serving \& Robot Control Interfaces}] (laneB) {};
  \end{scope}
\end{tikzpicture}
\caption{\textbf{Task, policy, and training processes use separate environments.} (a) The native LIBERO worker exchanges observations and actions with a policy worker. The SmolVLA trainer reads the dataset and exports a checkpoint for subsequent evaluation. (b) Teleoperation, JSON-over-gRPC, and legacy asynchronous serving use separate interfaces.}
\label{fig:runtime-isolation}
\end{figure}

Figure~\ref{fig:runtime-isolation} shows the recommended runtime layout. Core simulation uses \code{.venv}. The lightweight CLI can run in \code{.venv-workflows} and launch isolated workers under \code{profiles/}. Managed task and policy workers communicate over Unix sockets using typed \code{unisis.policy.v1} gRPC. The trainer reads recorded datasets and writes a checkpoint and policy specification. Separate inference bridges use \code{unisis.json_policy} JSON-over-gRPC or the legacy LeRobot 0.6.1 protocol in \code{lerobot_async}. These endpoints have incompatible message formats.

For $\pi_{0.5}$ and X-VLA, \code{options.noise_device} defaults to \code{policy}. Our transfer runs explicitly select \code{cpu} to reduce differences in random inputs across devices. The worker draws noise for each action chunk and passes it to \code{select_action}. Matched noise seeds do not guarantee identical trajectories.

\subsection{Model-Independent Decisions, Teleoperation, and Simulation-First Robot Interfaces}
Discrete decision clients implement \code{DecisionBackend} in \code{unisis/teleop/contracts.py}. A request supplies the task, measured scene state, permitted actions, and optional feedback. The response selects an action and may include confidence and a reason.
\begin{equation}
\begin{aligned}
\mathrm{decide}:\ &\texttt{DecisionRequest}(\mathrm{task},\ \texttt{SceneObservation},\ \mathrm{actions},\ \texttt{StepFeedback}) \\
&\longrightarrow \texttt{Decision}(\mathrm{action\_id},\ \mathrm{probabilities},\ \mathrm{confidence},\ \mathrm{reason}).
\end{aligned}
\end{equation}
\code{SceneObservation} stores the IK link origin and physical tool-center point (TCP) separately. The \code{decision_state} helper computes world-frame object offsets from the measured TCP for remote requests. Examples include local MLX inference, chat completions, typed HTTP selection, and a hierarchical planner and selector. The HTTP experiments in Section~\ref{sec:eval} use structured state observations.

Human teleoperation examples include keyboard control, MediaPipe hand tracking, RealSense RGB-D, and AnyTeleop~\citep{anyteleop}. SO-101 examples require an explicit port or remote endpoint to send hardware commands. The local motor driver checks calibration and reads initial joint positions before enabling torque. Tests exercise this sequence and error handling with a simulated motor bus.

\section{System Verification and Empirical Evaluation}
\label{sec:eval}
We evaluate final poses, solver tracking, workflow contracts, and policy behavior in four suites. The SO-101 tests use a simulated motor bus and include no physical robot trials.

\paragraph{Experimental Setup.}
We ran the physics tests on Apple Silicon CPUs. The reaching and solver tests used a 2~ms simulation step. Policy inference for $\pi_{0.5}$ used PyTorch MPS, with CPU noise sampling for the cross-engine comparison. Native LIBERO ran in an isolated worker. We distinguish simulation steps from elapsed wall time throughout.

\subsection{Cross-Backend Physics Parity, Soft-Body Deformation, and Synchronized Sensing}
Across Genesis, MuJoCo, and Newton (\code{SolverSteel}), Unisis executes an identical Franka FR3 inverse-kinematics and $5\text{ cm}$ free-box drop task (350 steps at $dt = 2\text{ ms}$ in isolated subprocesses) within \textbf{0.17~mm} maximum pairwise final end-effector difference ($0.000166\text{ m}$) and \textbf{0.11~mm} maximum cube resting-height difference ($0.000108\text{ m}$, Table~\ref{tab:parity}). All three engines converge within $5\text{ mm}$ of the $(0.45, 0.12, 0.35)\text{ m}$ target and settle the cube within $0.11\text{ mm}$ of its $0.025\text{ m}$ half-height, while CPU throughput scales from Newton/\code{SolverSteel} ($493.0\text{ steps/s}$) to Genesis ($2743.0\text{ steps/s}$) and MuJoCo ($9907.4\text{ steps/s}$).

\begin{table}[ht]
\centering\small
\caption{\textbf{Final end-effector positions differ by at most 0.17~mm.} Franka FR3 IK tracking and $5\text{ cm}$ free-box drop on CPU (350 steps, $dt=2\text{ ms}$). IK error measures distance to the target. Best per column in \textbf{bold}.}
\label{tab:parity}
\setlength{\tabcolsep}{6pt}
\begin{tabular*}{\textwidth}{@{\extracolsep{\fill}}llcccc@{}}
\toprule
Backend & Solver & IK Error (mm) $\downarrow$ & Cube Rest Z (m) & Step Time (ms) $\downarrow$ & Throughput (steps/s) $\uparrow$ \\
\midrule
Genesis & Native & 4.602 & 0.02497 & 0.365 & 2743.0 \\
MuJoCo & Native & 4.496 & 0.02489 & \textbf{0.101} & \textbf{9907.4} \\
Newton & \code{SolverSteel} & \textbf{4.441} & \textbf{0.02500} & 2.028 & 493.0 \\
\bottomrule
\end{tabular*}
\end{table}

Beyond rigid bodies, the soft-body verification scene (\code{jelly_flex.yaml} in MuJoCo, 180 steps, 128 vertices) compresses under impact from $0.24\text{ m}$ to $0.22022\text{ m}$ thickness (\code{compression_ratio} $= 0.91758$) and spreads laterally from $0.56\text{ m}$ to $0.59154\text{ m}$ (\code{spread_ratio} $= 1.05633$). Complementing dynamics, Figure~\ref{fig:multiview} confirms three synchronized RGB streams captured at frozen Genesis simulation time $t = 2.2\text{ s}$ with zero elapsed physics steps, while unit tests verify zero FOV cross-talk across distinct-FOV MuJoCo cameras.

\subsection{Controlled Newton Solver Evaluation}
\begin{figure}[ht]
\centering
\includegraphics[width=\linewidth]{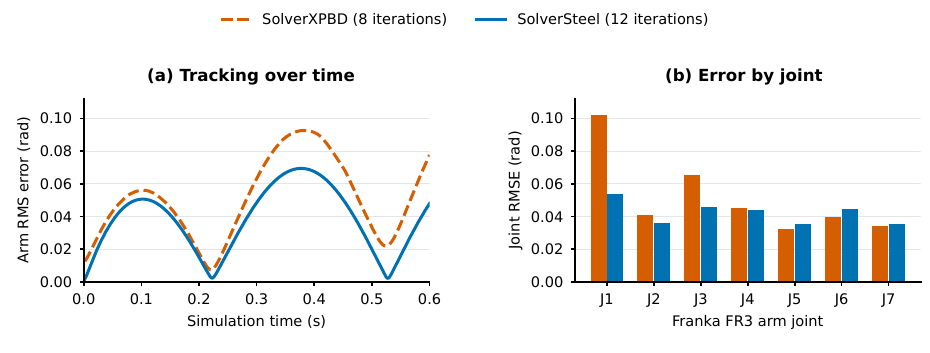}
\caption{\textbf{\code{SolverSteel} reduces arm RMSE by 24.4\% over the tested trajectory.} (a) Step-wise 7-joint arm RMS tracking error over 300 CPU steps ($dt=2\text{ ms}$, Round 1). (b) Per-joint RMSE across Franka FR3 joints \code{J1}--\code{J7}, showing the largest reductions on joints \code{J1} ($-47.2\%$) and \code{J3} ($-30.4\%$).}
\label{fig:newton-solvers}
\end{figure}

Under matched structure on Newton 1.8.0 (11 bodies, 56 shapes, 15 DoFs, Franka FR3 URDF plus $0.04\text{ m}$ contact cube on CPU, $dt=2\text{ ms}$, 4 interleaved rounds $\times$ 300 steps), \code{SolverSteel} outperforms \code{SolverXPBD} by reducing median arm tracking RMSE by \textbf{24.4\%} ($0.0426$ vs.\ $0.0563\text{ rad}$) and peak joint error by \textbf{50.9\%} ($0.0887$ vs.\ $0.1807\text{ rad}$, Table~\ref{tab:newton-solvers} and Figure~\ref{fig:newton-solvers}). Per-joint error decomposition shows that the largest reductions occur at two proximal joints (\code{J1}: $0.1020 \to 0.0539\text{ rad}$, $-47.2\%$; \code{J3}: $0.0656 \to 0.0456\text{ rad}$, $-30.4\%$). The solvers use different iteration counts, so this comparison does not isolate the effect of the integration method. All timed rounds record zero Warp JIT loads, $0.0$ reset discrepancy across state buffers, $0.0$ repeat trajectory drift, and 4-row cube contact across all 300 steps, trading a modest CPU step cost ($1.92$ vs.\ $1.46\text{ ms/step}$) for tighter tracking.

\begin{table}[ht]
\centering\small
\caption{\textbf{Newton \code{SolverSteel} improves arm joint tracking by 24.4\% over \code{SolverXPBD} with zero reset error.} Controlled CPU comparison on Franka FR3 with cube/plane contact (Newton 1.8.0, 4 interleaved rounds $\times$ 300 steps, $dt=2\text{ ms}$). Best in \textbf{bold}.}
\label{tab:newton-solvers}
\setlength{\tabcolsep}{4pt}
\begin{tabular*}{\textwidth}{@{\extracolsep{\fill}}lcccccc@{}}
\toprule
Solver & Step (ms) $\downarrow$ & Arm RMSE (rad) $\downarrow$ & Peak (rad) $\downarrow$ & Finger RMSE (m) $\downarrow$ & Reset Err & Contacts \\
\midrule
\code{SolverXPBD} (8 iter) & \textbf{1.46} & 0.0563 & 0.1807 & \textbf{0.0053} & 0.0 & 300 / 300 \\
\code{SolverSteel} (12 iter) & 1.92 & \textbf{0.0426} & \textbf{0.0887} & 0.0055 & 0.0 & 300 / 300 \\
\bottomrule
\end{tabular*}
\end{table}

\newpage
\subsection{Control Plane, Validation, Primitives, and Native LIBERO Actions}
\begin{itemize}
\item \textbf{CLI Control Plane:} Passes 6/6 contract checks (\code{capabilities}, \code{doctor}, \code{primitives}, \code{scene validate}, stdin \code{--set} overrides, and structured \code{WorkflowError} exit code 2 on \code{invalid_input}).
\item \textbf{Declarative Safety Validation:} On MuJoCo (\code{lift_safety_bundle.yaml}) across three randomized initial XY poses, \code{ValidationEngine} separates \code{safe_lift} (\code{success_hold}, step 56), \code{unsafe_tilt} (\code{unsafe} at step 22 after \code{tilt_deg} $> 25^\circ$ for 5 steps, preceded by a $> 10^\circ$ warning), and \code{timeout_low_lift} (\code{timeout}, step 44).
\item \textbf{Primitives and \code{unisis.json_policy}:} A 5-step \code{PrimitiveSpec} plan lifts the target cube by $0.139\text{ m}$ ($0.125\text{ m}$ to peak $0.264\text{ m}$) and shifts $0.120\text{ m}$ in XY; a 35-step Newton \code{unisis.json_policy} loop without images records $0.779\text{ ms}$ mean RPC latency ($1.103\text{ ms}$ max) with $0.0406\text{ rad}$ max arm error and $1\times 10^{-6}\text{ m}$ finger error.
\item \textbf{Native LIBERO action audit.} We evaluated \code{lerobot/pi05-libero} (revision \code{9ba5431}) on \code{libero_object} task 0 at 20~Hz with seeds 0, 1, and 2. The three successful episodes lasted 144, 141, and 176 steps. Clipping changed at least one of seven components on 46, 53, and 35 steps, respectively (\textbf{134/461}, 29.1\%). For all 461 steps, the saved \code{applied_action} exactly matched the elementwise clipping of \code{raw_action} to $[-1,1]$. This trajectory check does not cover dataset serialization or fine-tuning.
\end{itemize}

\subsection{Cross-Engine \texorpdfstring{$\pi_{0.5}$}{pi0.5} Transfer and Paired HTTP \texorpdfstring{\code{DecisionBackend}}{DecisionBackend} Evaluation}
For each of three \code{libero_object} tasks, we ran \code{lerobot/pi05-libero} on three backends with initial state index 0, reset seed 0, and CPU noise seeds 0, 1, and 2 (27 episodes, 280-step limit). Following a policy release command, success required the native goal, a gripper opening of at least 0.07~m, and object motion of at most 1~mm per tick for 20 consecutive ticks. We continued native stepping after the first goal signal to check stability. On Newton and Genesis, hand geometry places the physical tool center 6.5~mm farther along the hand axis than in native LIBERO. Newton Steel also disables joint dry friction on CPU.

\begin{figure}[ht]
\centering
\includegraphics[width=\linewidth]{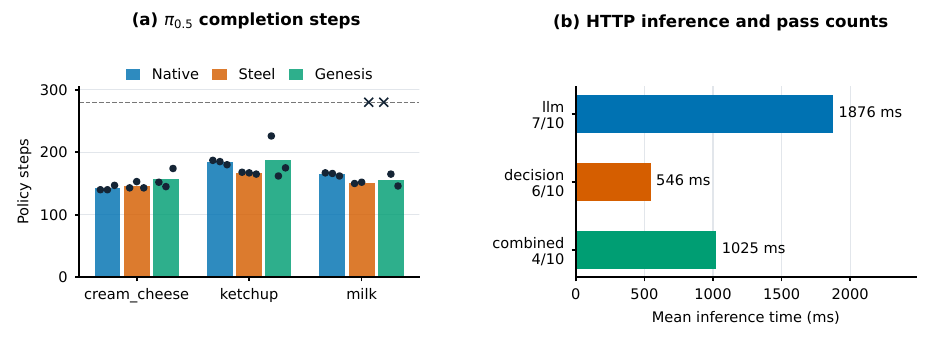}
\caption{\textbf{Policy outcomes and HTTP inference times.} (a) Bars average successful runs. Dots show individual successes and crosses mark 280-step timeouts. (b) Bars show mean inference time for each configuration, with episode pass counts alongside. The models and observation histories differ across configurations.}
\label{fig:policy-decision}
\end{figure}

Native LIBERO passed 9/9 trials. Newton and Genesis each passed 8/9 (Table~\ref{tab:pi05}). Both timeouts occurred on \code{milk}, with seed 2 on Newton and seed 0 on Genesis. Figure~\ref{fig:policy-decision} shows the individual runs alongside successful-run means.

\begin{table}[ht]
\centering\footnotesize
\caption{\textbf{Cross-engine $\pi_{0.5}$ transfer achieves 8/9 success on both Newton/\code{SolverSteel} and Genesis.} Controlled verification suite across three \code{libero_object} tasks (3 CPU noise seeds each, 20-tick post-release stability criterion).}
\label{tab:pi05}
\setlength{\tabcolsep}{3pt}
\begin{tabular*}{\textwidth}{@{\extracolsep{\fill}}llcccc@{}}
\toprule
Backend & Arm Controller & Task 1 (\code{cream_cheese}) & Task 4 (\code{ketchup}) & Task 7 (\code{milk}) & Total $\uparrow$ \\
\midrule
Native LIBERO & \code{robosuite} OSC & 3 / 3 & 3 / 3 & 3 / 3 & \textbf{9 / 9} \\
Newton (\code{SolverSteel}) & Official Newton OSC (500~Hz) & 3 / 3 & 3 / 3 & 2 / 3 & 8 / 9 \\
Genesis & Cartesian IK + gripper ramp & 3 / 3 & 3 / 3 & 2 / 3 & 8 / 9 \\
\bottomrule
\end{tabular*}
\end{table}

We paired initial states for five staged Franka motion tasks with two repeats per HTTP configuration (Table~\ref{tab:decision}). The mean inference time for four-turn Qwen3.8-27B chat was 3.4 times that of single-step \code{d3-turbo} selection. The comparison varies both model and history, so it cannot isolate an interface effect. Mean simulation plus control time ranged from 17.7 to 19.4~ms across configurations. Individual steps reached 129.22~ms, with 137 of 765 at or above 20~ms. The combined configuration logged 13 unterminated JSON strings.

\begin{table}[ht]
\centering\small
\caption{\textbf{HTTP decision configurations across 30 episodes.} Times average the recorded decisions in each row. Wall time includes inference, simulation, control, and other step overhead.}
\label{tab:decision}
\setlength{\tabcolsep}{5pt}
\begin{tabular*}{\linewidth}{@{\extracolsep{\fill}}llrrrr@{}}
\toprule
Mode & Model and context & Decisions & Passed & Inference (ms) & Wall (ms) \\
\midrule
\code{llm} & Qwen3.8-27B, four turns & 256 & 7/10 & 1876.1 & 1894.9 \\
\code{decision} & d3-turbo, single step & 256 & 6/10 & 546.2 & 566.8 \\
\code{combined} & Planner + selector & 253 & 4/10 & 1024.7 & 1045.3 \\
\bottomrule
\end{tabular*}
\end{table}

\section{Discussion and Limitations}
\label{sec:limitations}
The experiments have six limitations.
\begin{itemize}[itemsep=1.5pt,topsep=2pt]
\item \textbf{Dynamical and Visual Non-Equivalence:} Abstracting scene graphs and actuators does not make contact solvers, controllers (\code{robosuite} OSC vs.\ Newton OSC vs.\ Genesis IK), or offscreen lighting identical across engines~\citep{simpler}.
\item \textbf{Newton Validation Reset Limits:} Declarative \code{unisis.validation/v1} trajectory bundles with reset-time dynamic-body pose randomization support Genesis and MuJoCo; Newton validation reset sync is explicitly rejected.
\item \textbf{Physical feasibility.} Workflow schema validation checks configuration fields. Static scene validation also inspects asset references. Stability and task completion require separate simulation and trajectory checks.
\item \textbf{HTTP comparison.} The configurations differ in model, observation history, and planning protocol. The paired trials do not determine the individual effects of these choices on latency or task success.
\item \textbf{Boundary Verification Scale:} The cross-engine $\pi_{0.5}$ (27 episodes) and HTTP \code{DecisionBackend} (30 episodes) suites verify architectural and protocol boundaries rather than broad policy generalization across large task distributions.
\item \textbf{Hardware scope.} The simulated bus tests cover local driver behavior. Physical stopping performance, remote transport failures on hardware, and closed-loop manipulation remain untested.
\end{itemize}

\section{Conclusion}
\label{sec:conclusion}
Unisis gives coding agents and researchers a shared interface for constructing scenes, checking physical behavior, and evaluating robot policies. The reaching test shows close agreement in final poses, while the Newton experiment quantifies tracking error over a trajectory. Recording the environment input made it possible to identify exactly which policy commands changed before execution. The transfer trials show that the same policy can complete three tasks across distinct physics and control stacks, with two timeouts on \code{milk}. Testing more initial states and physical hardware remains future work.

\FloatBarrier
\renewcommand{\bibfont}{\footnotesize}
\setlength{\bibsep}{0pt}
\bibliographystyle{abbrvnat}
\bibliography{references}
\end{document}